\documentclass[letterpaper]{article} 
\usepackage{aaai2027} 
\usepackage[hyphens]{url}  
\usepackage{graphicx} 
\usepackage{natbib}  
\usepackage{caption} 
\usepackage{algorithm}
\usepackage{algorithmic}
\usepackage{newfloat}
\usepackage{listings}
\DeclareCaptionStyle{ruled}{labelfont=normalfont,labelsep=colon,strut=off} 
\floatstyle{ruled}
\newfloat{listing}{tb}{lst}{}
\floatname{listing}{Listing}

\usepackage{booktabs}
\usepackage{siunitx}
\usepackage{etoolbox}
\robustify\bfseries
\nocopyright

\usepackage{tcolorbox}
\tcbuselibrary{skins,breakable}
\newtcolorbox{takeaway}{colback=black!3, colframe=black!60, boxrule=0.4pt,
  leftrule=2.2pt, arc=1pt, left=5pt, right=5pt, top=4pt, bottom=4pt,
  boxsep=0pt, before skip=6pt, after skip=6pt}
\newtcolorbox{takeawaybox}[1]{enhanced, breakable, colback=black!2,
  colframe=black!18, boxrule=0.4pt, arc=1.2pt, left=4pt, right=4pt, top=2pt,
  bottom=2pt, before skip=3pt, after skip=3pt,
  borderline west={1.4pt}{0pt}{black!55}, title=#1,
  fonttitle=\bfseries\footnotesize, coltitle=black,
  attach boxed title to top left={xshift=6pt,yshift*=-\tcboxedtitleheight/2},
  boxed title style={colback=white, colframe=black!18, boxrule=0.4pt,
    arc=1pt, left=4pt, right=4pt, top=1pt, bottom=1pt}}

\title{Time-Series Foundation Models for Pre-Season\\ Yield  Forecasting in Data-Sparse Sub-Saharan Africa}

\author{Abdoul Aziz Bonkoungou\textsuperscript{\rm 1}\corresponding, Abdoul Kader Kabor\'e\textsuperscript{\rm 1}, Jacques Klein\textsuperscript{\rm 1}, Tegawend\'e F. Bissyand\'e\textsuperscript{\rm 1,2}}
\affiliations{\textsuperscript{\rm 1}Interdisciplinary Centre for Security, Reliability and Trust (SnT), University of Luxembourg, Luxembourg\\
\textsuperscript{\rm 2}Centre d'Excellence CITADEL, Ouagadougou, Burkina Faso\\
\{abdoul.bonkoungou, abdoulkader.kabore, jacques.klein, tegawende.bissyande\}@uni.lu}

\begin{document}

\maketitle


\begin{abstract}
Early warning of harvest failure is central to famine prevention, but the
official subnational yield estimates that anchor food-security monitoring in
Sub-Saharan Africa are short, irregular, and noisy, and the agencies
that most need forecasts can least afford to build them. Time-series
foundation models (TSFMs) promise forecasting without model fitting: a frozen
pretrained checkpoint, run on a CPU. We present, to our knowledge, the first
zero-shot evaluation of TSFMs on such data: 1{,}104 maize, sorghum, and millet
yield series from 15 countries (HarvestStat-Africa), under a leakage-free
rolling-origin protocol (4{,}152 one-step forecasts, 2019--2024) comparing ten
checkpoints from four families against local, global, tabular, and
climatological baselines. Three TSFM families lead every
time-series baseline on typical error for every crop (relative MAE
0.658--0.664 vs.\ 0.679), a 2--3\% margin that is suggestive rather than
decisive and does not extend to RMSE, which ties or trails the
best baseline (0.42 vs.\ 0.42\,t/ha for maize, 0.35 vs.\ 0.34 for sorghum,
0.37 vs.\ 0.35 for millet). TabPFN on lag features matches them
(0.664): the gain comes from pretrained priors, and the TSFM interface
removes the feature pipeline. A lightly fine-tuned 48M checkpoint is the best
history-only model (relative MAE 0.653, RMSE 0.38\,t/ha), and among units
that keep reporting, the 205M model best ranks bottom-quintile harvests
(AUROC 0.742). The advantage holds only one year ahead; once within-season
satellite covariates exist, TabPFN with them is best overall (0.632), while
zero-shot covariate conditioning fails. For pre-season risk profiling, a
frozen or lightly fine-tuned checkpoint is a defensible default for a small
team.
\end{abstract}

\begin{links}
  \link{Code}{https://github.com/azizYaaba/tsfm-yield-africa}
\end{links}

\section{Introduction}
\label{sec:intro}

Early warning of harvest failure can save lives: a timely signal buys months to act before a crisis peaks.
When famine struck Somalia in 2011, early-warning systems flagged the risk almost a year in advance, a lead time that could have averted the worst; yet an estimated 258{,}000 people died, half of them children under five~\citep{checchi2013mortality}, because that warning did not translate into response in time~\citep{hillbruner2012,maxwell2012}.

Realizing this potential begins with an early, subnational read on where production is failing: the risk profiles that externally funded systems such as the USAID-supported FEWS~NET~\citep{funk2019fewsnet} maintain across Sub-Saharan Africa.
The earlier such a profile is available, before planting and before any satellite signal, the more proactive the response it enables.

Official subnational yields are themselves \emph{estimates}: figures that
national agencies and FEWS~NET derive from survey designs, published
\emph{once a year}, spanning a few decades at best, and arriving as irregular,
noisy panels whose quality is itself a long-standing development
concern~\citep{carletto2017tragedy,jerven2013}. 
In this regime, the default
reference is climatology (predict the historical
mean)~\citep{basso2019yield,meroni2021gains}. Anything better, a local model
fitted per series or a global model pooled across many
series~\citep{montero2021global}, demands the modeling expertise and continual
maintenance that operational agencies in low-resource settings can rarely
afford.
This is the under-resourced data work that high-stakes AI generally
depends on and rarely funds~\citep{sambasivan2021}. The result is a capability
gap, not only a statistical one: the regions facing the highest food-security
risk are the least able to field the forecasting systems the AI community builds for data-rich settings~\citep{tomasev2020}.

Time-series foundation models (TSFMs) such as
Chronos~\citep{ansari2024chronos}, TimesFM~\citep{das2024timesfm}, and
Moirai~\citep{woo2024moirai} promise to close that gap from an unexpected
direction: forecasting without model fitting, from a frozen pretrained
checkpoint, on a CPU. For a national statistics office or an early-warning
unit, that is a qualitative change: it removes the pipeline, the ML expertise,
and the compute that currently separate published forecasting research from
operational practice. But published TSFM evaluations, and
the benchmarks built for them~\citep{aksu2024gift}, are dominated by long,
high-frequency series from energy, traffic, and retail; annual data appear
only through the curated yearly subsets of the
M-competitions~\citep{makridakis2020m4} and the Monash
archive~\citep{godahewa2021monash}, mostly clean national-level indicators.
No one has tested whether foundation models are competitive on the short,
sparse, uncurated subnational official statistics in which most development
data exists.

\begin{figure*}
    \centering
    \includegraphics[width=1\linewidth]{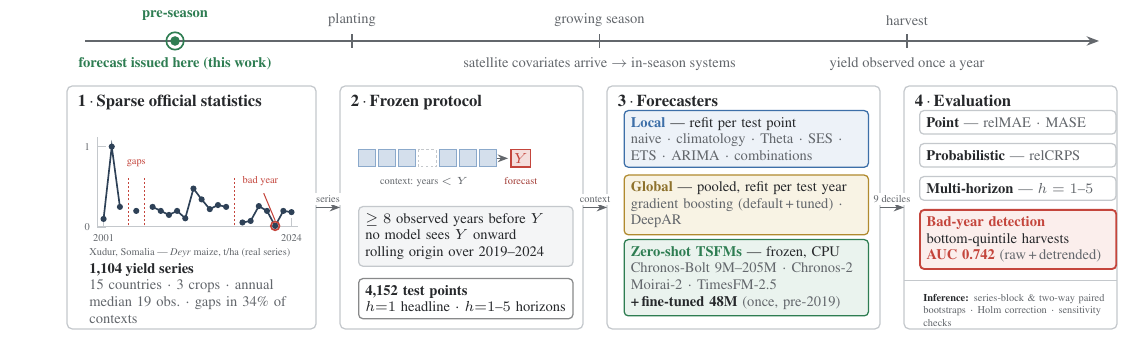}
    \caption{Overview. We ask whether a frozen TSFM can profile pre-season
  harvest risk from official statistics alone, before any covariate of the
  season exists (top); panels 1--4 follow the pipeline from data to
  evaluation.}
    \label{fig:overview}
\end{figure*}

We answer this question on 1{,}104 subnational maize, sorghum, and millet
yield series from the HarvestStat-Africa archive~\citep{lee2025harveststat},
benchmarking ten zero-shot TSFM checkpoints from four families (plus one
fine-tuned variant) against local, global, tabular, and climatological baselines
under a frozen, leakage-free rolling-origin protocol
(Figure~\ref{fig:overview}). This work is distinguished by two things: we frame
pre-season risk profiling on official yield estimates, and we evaluate it
across four tasks (point, probabilistic, multi-horizon, and low-tail detection)
with dependence-aware inference and robustness checks that map where the
advantage holds and where it breaks.
Our contributions:

\begin{itemize}
  \item \textbf{First TSFM benchmark on official subnational yield estimates}
  (to our knowledge): 4{,}152 rolling-origin forecasts over 1{,}104 series,
  15 countries, and 3 crops, released in full.
  \item \textbf{Zero-shot leads the time-series baselines, by a small
  margin.} TSFMs at or above 48M parameters outrank every local and global
  baseline we trained in relative MAE for each crop; the 2--3\% lead is
  suggestive rather than decisive, does not extend to RMSE for sorghum and
  millet, and is matched by a tabular foundation model on lag features.
  \item \textbf{An operationally relevant separation.} The 205M model is the
  best-ranked history-only detector of bottom-quintile harvests (area under
  the ROC curve, AUC 0.742) among units that keep reporting.
  \item \textbf{Two boundaries.} The advantage holds only one year ahead and
  does not carry over to in-season covariate use, where feature-based models
  with satellite covariates take the lead.
\end{itemize}

We organize the evaluation around five research questions.
\textbf{RQ1}: to what extent do frozen zero-shot TSFMs match or beat
specialized local and global forecasters here? \textbf{RQ2}: to what extent
does the answer depend on model scale and generation? \textbf{RQ3}: to what
extent does the advantage survive horizons beyond one year? \textbf{RQ4}: to
what extent do TSFM predictive distributions detect operationally critical
bad years, and at what operating points? \textbf{RQ5}: what do light
fine-tuning and within-season satellite covariates change?

\section{Related Work}
\label{sec:related}

\paragraph{Time-series forecasting.} TSFMs such as Chronos and its Bolt
variant \citep{ansari2024chronos,chronosbolt2024}, Chronos-2
\citep{ansari2025chronos2}, TimesFM \citep{das2024timesfm,timesfm25card2025},
and Moirai \citep{woo2024moirai,liu2026moirai2} are evaluated on corpora and
benchmarks \citep{godahewa2021monash,aksu2024gift} whose yearly content is
limited to forecasting-competition subsets
\citep{makridakis2020m4,makridakis2022m5}: curated, mostly complete series,
often in the models' training mixes. Those competitions
also set the strong baselines for short annual data (exponential smoothing,
Theta \citep{assimakopoulos2000theta}, combinations), and the
locality--globality literature \citep{montero2021global} shows when pooling
helps; we include these with scaled metrics \citep{hyndman2006mase} and proper
scoring \citep{gneiting2007proper}. 
Our data differs on the axes that matter: shorter, irregular (34\% of
contexts have interior gaps), subnational, and uncurated. To our knowledge no such model has been tested on it.

\paragraph{Agricultural yield forecasting.} Yield prediction has a long
lineage in AI, from deep learning on remote sensing \citep{you2017} and
satellite-based yield mapping \citep{lobell2015scym} to operational
within-season systems built on weather and
Earth-observation (EO) features
\citep{basso2019yield,aghakouchak2015satellite,paudel2021ml,meroni2021gains},
including Africa-focused monitoring \citep{nakalembe2021eo,funk2019fewsnet};
preseason climate-driven forecasts are skillful in places
\citep{anderson2024preseason}. \citet{sabo2026rows} show that the tabular
foundation model TabPFN \citep{hollmann2025tabpfn} simplifies in-season
yield prediction from EO features; we include it as a baseline. CY-Bench
\citep{kallenberg2026cybench} benchmarks the same FEWS NET source but in season, with covariates and classical ML, no foundation models. Our
task is upstream: a pre-season, history-only outlook on statistics whose known quality limits
\citep{carletto2017tragedy,jerven2013} we treat explicitly.

\paragraph{ML for food-security early warning.} A parallel literature predicts
food-security \emph{outcomes} directly, from market and rainfall indicators
\citep{lentz2019} and substitutes for missing surveys \citep{martini2022} to
news streams \citep{balashankar2023} and satellite welfare proxies
\citep{jean2016}. All presuppose maintained multi-source pipelines and
modeling capacity that low-resource agencies often lack
\citep{sambasivan2021}. We ask
instead how much pre-season skill comes from the yield record alone.

\section{Data and Evaluation Protocol}
\label{sec:setup}

\paragraph{Series.} HarvestStat-Africa v1.2~\citep{lee2025harveststat}\footnote{Version
1.2 (2026-05-05) of \url{https://github.com/HarvestStat/HarvestStat-Africa},
extending \citet{lee2025harveststat} beyond 2022; MIT License (GitHub),
CC0~1.0 (Dryad). No new data collected.}
harmonizes official subnational yield estimates for Sub-Saharan Africa,
compiled primarily from the FEWS~NET Data Warehouse and national agencies. A
series is one administrative unit $\times$ crop (maize, sorghum, millet)
$\times$ named season, with yield (t/ha) observed once per harvest year (one
\emph{unit-season}); we use 2001--2024. Mean observed yield in the test set
is 1.26\,t/ha (s.d.\ 1.19): 1.52 for maize, 1.04 for sorghum, 0.98 for
millet.

\paragraph{Protocol (frozen).} We forecast one step ahead with a rolling
origin over test years $Y \in \{2019,\dots,2024\}$. A (series, $Y$) pair is a
test point iff the series has $\ge 8$ observed years strictly before $Y$ and
an observed yield in $Y$; every model sees only data from years $<Y$. The $\ge 8$ floor is deliberately below the
13--14 minimum of the M-competitions
\citep{makridakis2020m4,makridakis2022m5}, retaining the short, sparse series we target. This yields \textbf{4{,}152 test points} (2{,}008 maize, 1{,}400
sorghum, and 744 millet) from \textbf{1{,}104 series} in \textbf{15
countries}; context lengths range from 8 to 23 observations
(median 19). Interior gaps affect 34\% of test contexts. TSFM inputs and the auto-selected
AutoETS/ARIMA/Theta baselines, which require a regular grid, are linearly
interpolated; the other local baselines use observed values only. Requiring an observed yield in $Y$ introduces a
survivorship caveat (Section~\ref{sec:badyear}). Later test years are sparser (960 points in 2019 to 247 in 2024), as
recent statistics are still being published; pooling over test points weights
each year by its realized count.

\paragraph{Metrics and inference.} With $y_i$ the observed yield and
$\hat y_i$ the forecast at test point $i$, we report
$\mathrm{MAE}=\frac{1}{N}\sum_i|\hat y_i-y_i|$ and
$\mathrm{RMSE}=(\frac{1}{N}\sum_i(\hat y_i-y_i)^2)^{1/2}$ in t/ha, and the
continuous ranked probability score (CRPS), approximated from nine decile
forecasts by mean quantile loss~\citep{gneiting2007proper}. MAE is the
primary metric because it is robust to outliers in administrative estimates;
RMSE additionally penalizes large misses. Each is also normalized by the
corresponding error of full-history climatology (relMAE, relRMSE, relCRPS;
$<1$ beats climatology), which makes crops comparable, and we add the mean
absolute scaled error (MASE)~\citep{hyndman2006mase} under test-point and
per-series weighting to confirm that rankings are not an artifact of pooling.
All forecasts are clipped at zero. Errors are dependent within a series and,
through common shocks, across series within a year; our primary test is a
\emph{series-block} paired bootstrap (20{,}000 draws; $p$-values are one-sided in the observed
direction), complemented by a two-way (series$+$year) bootstrap, per-year
sign counts, two-sided $p$-values, and a Holm correction over the four large
TSFMs. Consistency across countries is assessed by partial pooling: a mixed
model of the per-point error difference with a country random intercept and
a series variance component.

\paragraph{Baselines.} \emph{Local}, refit per test point: naive (the last
observed value), climatology, 5-year mean (of the last five observed
values), per-series OLS trend, simple exponential
smoothing (SES), damped-trend Holt, random walk with drift,
Theta~\citep{assimakopoulos2000theta,hyndman2008expsmoothing}, an
equal-weight Theta/SES/damped-Holt combination, and auto-selected AutoETS,
AutoARIMA, and AutoTheta. \emph{Global}: histogram gradient boosting
(GBM)~\citep{pedregosa2011sklearn} on lags, series statistics, trend, and
country/crop/season categoricals, pooled across all series and refit per
test year (a direct forecaster at every horizon) in two versions: fixed
default hyperparameters, and tuned over a 36-configuration grid validated on
pre-test years (2015--2018); plus a pooled DeepAR~\citep{salinas2020deepar}
(the better of two configurations, refit per test year). These baselines are \emph{what an under-resourced operational team can
realistically build and maintain}, and our conclusions are limited to them (Section~\ref{sec:discussion}). \emph{Tabular foundation
model}: following \citet{sabo2026rows}, TabPFN-2~\citep{hollmann2025tabpfn}
(open weights, defaults) receives the GBM's features and all
training rows before each test year in context; its point forecast is the
predictive median. Probabilistic versions use empirical past
quantiles (climatology), last value plus empirical quantiles of differences
between consecutive observed values (naive), SES plus in-sample
residual quantiles, and per-quantile GBM refits.

\paragraph{Foundation models.} Chronos-Bolt
tiny/mini/small/base (9M--205M)
\citep{ansari2024chronos,chronosbolt2024}, Chronos-2
(120M)~\citep{ansari2025chronos2}, Moirai-2.0-R-small (hereafter Moirai-2)
\citep{woo2024moirai,liu2026moirai2}, and TimesFM-2.5
(200M)~\citep{das2024timesfm,timesfm25card2025}, each producing nine decile
forecasts from the raw annual context in a single forward pass, with no
fine-tuning or covariates. A Moirai-1.1-R scale sweep
(small/base/large, 14M--311M) brings the total to ten checkpoints across
four families (appendix). We also evaluate a
\emph{fine-tuned} Chronos-Bolt small (2{,}000 steps on the pooled panel
truncated to years ${<}2019$, fine-tuned once rather than per test year,
which is slightly conservative relative to the yearly-refit baselines).

\section{Results}
\label{sec:results}

\begin{figure*}[t]
  \centering
  \includegraphics[width=0.92\textwidth]{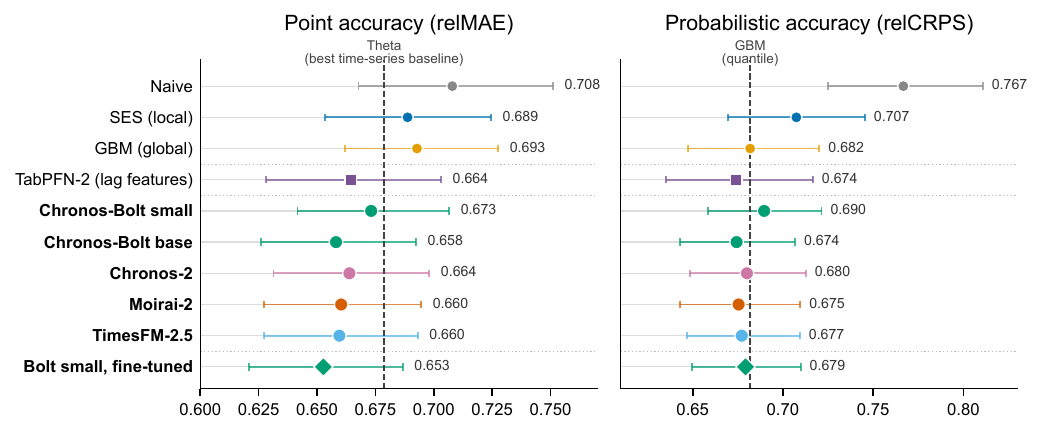}
  \caption{\textbf{Foundation models (bold) lead on point accuracy and reach
  parity on CRPS.} Error relative to climatology over 4{,}152 one-step
  forecasts (2019--2024). Whiskers are 95\% marginal bootstrap intervals;
  significance uses \emph{paired} tests (Table~\ref{tab:main}). Dashed
  lines: Theta and the quantile GBM; square: TabPFN on lag features;
  diamond: fine-tuned checkpoint.}
  \label{fig:main}
\end{figure*}

\subsection{RQ1: Point and Probabilistic Accuracy}
\label{sec:main-results}

Figure~\ref{fig:main} and Table~\ref{tab:main} summarize the frozen-protocol
comparison. \emph{First}, climatology is soundly beaten by everything, including the
naive forecast (relMAE 0.708). Among
local models the trend-capable Theta is strongest (0.679). Tuning the
global GBM helps only marginally (0.693 $\to$ 0.688), and a pooled DeepAR is
far from competitive (0.795): being neural and
global is not enough in this regime. \emph{Second}, the
zero-shot TSFMs lead every local and trained global baseline in typical error:
Chronos-Bolt base 0.658 (MAE 0.235\,t/ha vs.\ 0.243 for Theta and 0.246 for
the tuned GBM), Moirai-2 and TimesFM-2.5 both 0.660, Chronos-2 0.664. The
ordering is robust to weighting (test-point MASE: Chronos-Bolt base 0.986,
the only model below 1; per-series MASE 1.059, best) and holds for every
crop (Table~\ref{tab:crop}). TabPFN on the GBM's lag features matches the
TSFMs: relMAE 0.664, significantly ahead of the GBM, the tuned GBM, and
Theta ($p{\le}0.008$) and statistically indistinguishable from Chronos-Bolt
base ($p{=}0.11$ in TabPFN's favor at the series level) or from the
fine-tuned model; it is the best model for millet and the worst of the
leaders for maize. What the two foundation routes share is a pretrained
prior; what the TSFM adds is that it needs no feature pipeline. The lead does not hold for large errors: on RMSE the
zero-shot TSFMs lead for maize (0.418 vs.\ 0.453\,t/ha for the tuned GBM,
with Theta at 0.421), but TabPFN and the tuned GBM are as good or better
for sorghum (0.338 and 0.342 vs.\ 0.345) and the tuned GBM for millet
(0.349 vs.\ 0.372). Pooled, Chronos-Bolt base has RMSE 0.391 (relRMSE 0.706) vs.\ 0.401
(0.723). \emph{Third}, the lead is systematic in relative terms but small in
absolute terms. Under partial pooling, the gain of Chronos-Bolt base over
the tuned GBM is $+3.1$ points of series-mean yield ($z{=}2.3$), with a
positive shrunken effect in all 15 countries; in absolute units it is
$+22$\,kg/ha and not significant ($z{=}1.1$; positive in 11 of 15). What
separates countries is the type of series: year-to-year volatility is the
main driver of the TSFM gain ($z{=}4.3$ vs.\ Theta, $3.8$ vs.\ the tuned
GBM), and controlling for it removes the between-country variance against
Theta and two-thirds of it against the GBM. Smooth, strongly trending series
(77\% of Ethiopia's test points, 56\% of Ghana's, 3\% of Burkina Faso's)
favor trend extrapolation (relMAE: Theta 0.332, Chronos-Bolt base 0.339, GBM
0.400); noisy or flat series (85\% of Burkina Faso's, 65\% of Benin's) favor
the TSFM (0.886 vs.\ GBM 0.902, Theta 0.917); and where series are shortest
(Kenya, median 9 observations) the GBM's pooling across series helps.
\emph{Fourth}, the
statistical strength of the lead depends on the comparator.
Against Theta, the three leading TSFMs are significant at the series level
(one-sided block bootstrap $p{=}0.002$--$0.009$). Against the default GBM,
$p{=}0.015$--$0.037$ for the three leaders (Chronos-2 0.146), but none stays
below 0.05 after a Holm correction across the four large TSFMs
(0.062--0.146); a two-way series$+$year bootstrap gives
$p{=}0.027$--$0.045$. Against the \emph{tuned} GBM, $p{=}0.060$--$0.110$ even before
correction. \emph{Fifth}, on CRPS the field compresses:
the quantile GBM (0.682) and the large TSFMs (0.674--0.680) are at pooled
parity (per-series differences not significant for the three leaders).
This parity is a trade: the
leading TSFMs are the best-calibrated models here, while the sharper specialized
baselines undercover by 11--13 points (appendix).

\begin{takeawaybox}{Takeaway (RQ1)}
Zero-shot TSFMs lead every time-series baseline on typical error for every
crop, by a consistent 2--3\% relative MAE (about 0.01\,t/ha): suggestive,
not decisive, matched by TabPFN on lag features, and with no RMSE advantage
for sorghum and millet.
\end{takeawaybox}

\begin{table}[t]
  \caption{Main benchmark, pooled over 4{,}152 test points (lower is better;
  bold = column best; RMSE in t/ha). $p$: one-sided series-block bootstrap
  vs.\ the default global GBM on MAE; see Section~\ref{sec:main-results} for
  clustered and Holm-corrected versions. Bolt: Chronos-Bolt.}
  \label{tab:main}
  \centering
  \small
  \setlength{\tabcolsep}{1.6pt}
  \begin{tabular}{lccccl}
    \toprule
    Model & relMAE & RMSE & relCRPS & MASE & $p$ \\
    \midrule
    Climatology        & 1.000 & 0.554 & 1.000 & 1.538 & \\
    Naive (last value) & 0.708 & 0.418 & 0.767 & 1.052 & \\
    Linear trend       & 0.773 & 0.418 & --- & --- & \\
    SES                & 0.689 & 0.399 & 0.707 & 1.015 & \\
    Damped Holt        & 0.731 & 0.417 & --- & 1.077 & \\
    Theta              & 0.679 & 0.392 & --- & 1.010 & 0.413 \\
    Combination        & 0.684 & 0.394 & --- & --- & \\
    AutoETS            & 0.704 & 0.411 & --- & --- & \\
    AutoARIMA          & 0.720 & 0.413 & --- & --- & \\
    AutoTheta          & 0.707 & 0.405 & --- & --- & \\
    GBM (global)       & 0.693 & 0.403 & 0.682 & 1.028 & \\
    GBM tuned (global) & 0.688 & 0.401 & --- & --- & \\
    DeepAR (global)    & 0.795 & 0.428 & 0.805 & 1.203 & \\
    \midrule
    TabPFN-2 (lags)           & 0.664 & 0.400 & \textbf{0.674} & --- & $<$0.001 \\
    \midrule
    Bolt small (48M)          & 0.673 & 0.398 & 0.690 & 1.010 & 0.395 \\
    Bolt base (205M)          & 0.658 & 0.391 & \textbf{0.674} & \textbf{0.986} & 0.037 \\
    Chronos-2 (120M)          & 0.664 & 0.396 & 0.680 & --- & 0.146 \\
    Moirai-2                  & 0.660 & 0.388 & 0.675 & 1.003 & 0.015 \\
    TimesFM-2.5 (200M)        & 0.660 & 0.389 & 0.677 & 1.002 & 0.018 \\
    \midrule
    Bolt small, fine-tuned    & \textbf{0.653} & \textbf{0.381} & 0.679 & 0.990 & $<$0.001 \\
    \bottomrule
  \end{tabular}
\end{table}

\begin{table}[t]
  \caption{Per-crop results: relMAE (rMAE) and RMSE (t/ha) on 2{,}008 maize,
  1{,}400 sorghum, and 744 millet test points (mean observed yield 1.52,
  1.04, 0.98\,t/ha); bold = column best. Bolt base: Chronos-Bolt base; FT: fine-tuned. All models are in
  the appendix.}
  \label{tab:crop}
  \centering
  \small
  \setlength{\tabcolsep}{2.2pt}
  \begin{tabular}{lcccccc}
    \toprule
    & \multicolumn{2}{c}{Maize} & \multicolumn{2}{c}{Sorghum} & \multicolumn{2}{c}{Millet} \\
    \cmidrule(lr){2-3}\cmidrule(lr){4-5}\cmidrule(lr){6-7}
    Model & rMAE & RMSE & rMAE & RMSE & rMAE & RMSE \\
    \midrule
    Naive             & 0.683 & 0.456 & 0.777 & 0.388 & 0.665 & 0.359 \\
    Theta             & 0.651 & 0.421 & 0.736 & 0.365 & 0.673 & 0.361 \\
    GBM tuned         & 0.678 & 0.453 & 0.709 & 0.342 & 0.682 & \textbf{0.349} \\
    TabPFN-2          & 0.663 & 0.451 & 0.684 & \textbf{0.338} & \textbf{0.631} & 0.356 \\
    \midrule
    Bolt base        & 0.646 & 0.427 & \textbf{0.683} & 0.345 & 0.654 & 0.373 \\
    Chronos-2         & 0.646 & 0.427 & 0.703 & 0.354 & 0.653 & 0.382 \\
    Moirai-2          & 0.640 & 0.418 & 0.707 & 0.351 & 0.645 & 0.372 \\
    TimesFM-2.5       & 0.638 & 0.418 & 0.704 & 0.351 & 0.653 & 0.375 \\
    \midrule
    Bolt small, FT & \textbf{0.632} & \textbf{0.410} & 0.703 & 0.347 & 0.632 & 0.358 \\
    \bottomrule
  \end{tabular}
\end{table}

\subsection{RQ2: Scale and Generation}
\label{sec:scale}

Within the Chronos-Bolt family (Figure~\ref{fig:scaleapp}), relMAE improves
monotonically from tiny (9M, 0.685) through mini (0.676) and small (0.673)
to base (0.658); relCRPS falls from 0.696 to 0.674 with a small
non-monotonicity at small. Base beats small significantly ($p{<}0.001$). The
tiny model already matches SES. The Chronos-Bolt checkpoints predate the
public release of the archive, so this curve is not a contamination artifact
(Section~\ref{sec:discussion}). Scale is not the whole story, however: in
the previous-generation Moirai-1.1 family, relMAE improves from small (14M,
0.701) to base (91M, 0.678) but regresses at large (311M, 0.690), and every
Moirai-1.1 size trails the newer Moirai-2 (0.660).

\begin{takeawaybox}{Takeaway (RQ2)}
Scale helps but is not the law: Chronos-Bolt improves monotonically with
size, yet Moirai-1.1 peaks at 91M; generation and training recipe matter at
least as much as parameter count.
\end{takeawaybox}

\subsection{RQ3: Horizon}
\label{sec:horizon}

\begin{figure}[t]
  \centering
  \includegraphics[width=0.98\columnwidth]{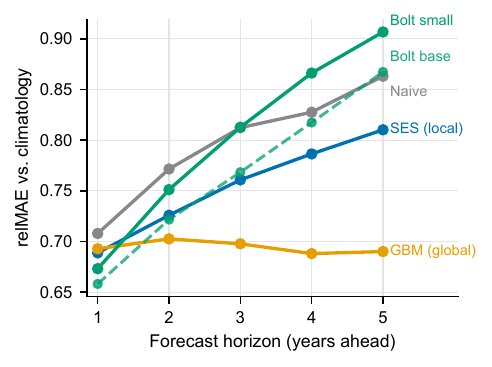}
  \caption{The TSFM advantage is horizon-1 only: Chronos-Bolt reaches naive
  level by $h{=}3$, while the direct-forecast GBM stays flat near 0.69.
  $n=4{,}152/3{,}997/3{,}848/3{,}780/3{,}717$ at $h=1/\dots/5$.}
  \label{fig:horizon}
\end{figure}

For horizon $h$, forecasts of year $Y$ may use only observations up to
$Y-h$ (context truncated for all models; the GBM is refit as a direct
$h$-step forecaster). The TSFM forecasts all $h$ steps in a single forward
pass (no autoregressive rollout), and we take step $h$ of the median
trajectory. Figure~\ref{fig:horizon} shows a clean crossover: Chronos-Bolt
small is best at $h{=}1$ (0.673) but degrades to 0.751 at $h{=}2$ and 0.813
at $h{=}3$, the level of the naive forecast (0.812), and the 205M base
model follows the same pattern attenuated (0.658/0.722/0.768), while the
per-horizon-refit GBM barely moves (0.693/0.703/0.698). The degradation
generalizes across all three families (at $h{=}3$: Moirai-2 0.752,
TimesFM-2.5 0.773, Chronos-2 0.765). Extending
to $h{=}4/5$, Bolt small falls \emph{below} the naive
forecast (0.866/0.907 vs.\ 0.828/0.863), Bolt base converges onto it
(0.818/0.867), and the direct GBM stays flat at 0.688/0.690. Scale mitigates
the degradation but does not remove it.

\begin{takeawaybox}{Takeaway (RQ3)}
The zero-shot advantage is a one-year phenomenon: every family reaches naive
level by $h{=}3$, while a per-horizon direct forecaster stays flat near
0.69. Practical guidance: a TSFM for the next season, a direct GBM for
multi-year outlooks.
\end{takeawaybox}

\subsection{RQ4: Detecting Bad Years}
\label{sec:badyear}

Beyond point accuracy, a central use of these statistics is pre-season
profiling of \emph{low-tail risk}. We define a bad year as a binary event:
an observed yield below the 20th percentile of the series' own past values
(a leakage-free, per-series threshold). Its base rate, the share of test
unit-seasons that are bad years, is 0.218. We read each model's predicted
event
probability off its nine-quantile forecast by interpolating the CDF at the
threshold, clipping outside the decile range to $[0.05, 0.95]$ (29--49\% of
thresholds fall outside a model's $[q_{10}, q_{90}]$; AUC is unchanged under
$[0,1]$ clipping). Chronos-Bolt base has the best AUC (0.742;
Chronos-2 0.740, Chronos-Bolt small 0.739, TimesFM-2.5 0.738, TabPFN 0.733, SES
0.727, GBM 0.720, naive 0.718, Moirai-2 0.712), and its lead is
significant against both specialized probabilistic baselines (series-block
bootstrap on the AUC difference: vs.\ SES 95\% CI $[0.001, 0.030]$,
$p{=}0.022$; vs.\ GBM $[0.007, 0.038]$, $p{=}0.003$). Because a
below-past-P20 event on trended series can partly be predicted by trend
alone, we repeat the analysis with a \emph{detrended} event (below the 20th
percentile of per-series OLS-trend residuals; base rate 0.314): Chronos-Bolt
base remains best-ranked (AUC 0.738) and its lead over SES is robust
($p{<}0.001$), while the lead over the GBM becomes borderline (two-sided
95\% CI $[-0.001, 0.024]$). On Brier the TSFM and the GBM are tied (0.152 vs.\ 0.153).
Probabilistic climatology is at chance (AUC 0.508) by construction.

\paragraph{Operationally.} At a fixed alert budget equal to the base rate
(flagging 21.8\% of unit-seasons, as many alerts as there are bad years),
Chronos-Bolt base has precision and recall of 0.433 (SES 0.402, GBM 0.436,
TabPFN 0.441):
57\% of alerts are false and 57\% of bad seasons are missed. Both costs are
real (wasted pre-positioning, unanticipated crises), so such a model is one
input to analysts, not a stand-alone alarm. At a 10\% false-positive rate, recall is 0.33 (SES 0.28, GBM 0.33).

\begin{figure}[t]
  \centering
  \includegraphics[width=0.86\columnwidth]{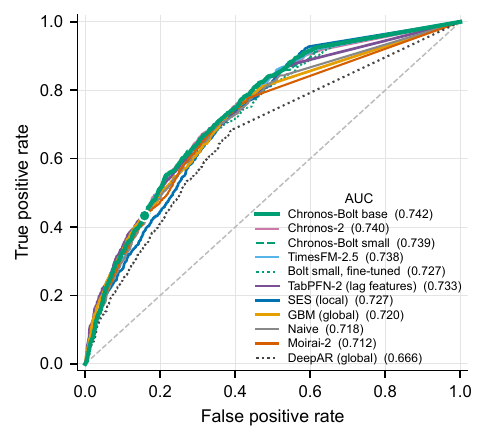}
  \caption{\textbf{Bad-year detection} (yield below the series' past 20th
  percentile, base rate 0.218): ROC of each model's event probability (AUC
  in the legend; all checkpoints in the appendix). The dot marks the alert
  budget for Chronos-Bolt base (21.8\% flagged); plateaus reflect
  probability clipping at $[0.05, 0.95]$.}
  \label{fig:badyear}
\end{figure}

\paragraph{Survivorship, quantified.} Requiring an observed outcome in $Y$
excludes 6{,}591 context-eligible (series, $Y$) pairs, more than the
4{,}152 evaluated. Of these, 88\% (5{,}826) are system-wide gaps: no unit of
that country $\times$ crop $\times$ season reported that year (missingness rises with reporting lag, from 45\% in 2019 to 87\% in 2024). Excluded units do not differ in prior
yield level (within-country$\times$crop percentile 0.505 vs.\ 0.500). Only
765 gaps are at the unit level while the system still reported, 206 of them
fresh dropouts, which follow an anomalously low last value as often as
continuing units do (29.1\% vs.\ 28.8\%). This does not suggest
crisis-driven exit but cannot rule it out: surveyors are sometimes not sent
to areas of crop failure~\citep{lee2025harveststat}. As a bound, if
\emph{every} unit-level gap were a crop failure, Chronos-Bolt base AUC would
fall from 0.742 to 0.644 and recall at the alert budget from 0.433 to 0.291
(0.712 and 0.393 for the fresh dropouts only). Our detection claims are
limited to units that keep reporting (ROC curves in
Figure~\ref{fig:badyear}).

\begin{takeawaybox}{Takeaway (RQ4)}
Among units that keep reporting, the TSFM is the best-ranked history-only
bad-year detector (AUC 0.742), but at a realistic alert budget more than
half of alerts are false and more than half of bad seasons are missed.
\end{takeawaybox}

\subsection{RQ5: Fine-Tuning and Within-Season Covariates}
\label{sec:covariates}

Two departures from the zero-shot setting (Table~\ref{tab:rq5}).
\emph{Light adaptation}: fine-tuning Bolt small for 2{,}000 steps on the
pooled pre-2019 panel yields the best history-only model (0.653),
significantly ahead of every time-series alternative including the zero-shot
205M model ($p{<}0.001$), though not of TabPFN ($p{=}0.40$). \emph{Covariates}: once the season is underway, seven
season-aggregate EO covariates (MODIS NDVI mean/max, CHIRPS precipitation and anomaly, ERA5
temperature and reference evapotranspiration, soil moisture), become available
at leads $L\in\{3,2,1,0\}$ months before
harvest. Adding them to the pooled GBM restores parity
with the best zero-shot TSFMs (0.657--0.661; $p{<}0.001$ vs.\ its univariate
score), which the fine-tuned history-only Bolt still matches ($p{=}0.53$ at
lead~0). Adding them to TabPFN gives the best model in the benchmark: relMAE
0.632 already three months before harvest and at harvest, significantly
ahead of the EO-equipped GBM ($p{<}0.001$) and of the fine-tuned Bolt
($p{=}0.004$), with bad-year AUC 0.766 and precision and recall of 0.50 at
the alert budget. But feeding the same
covariates to Chronos-2 through its native interface \emph{degrades} it at
every lead, below its univariate score (0.675--0.694 vs.\ 0.664): zero-shot
covariate conditioning does not yet transfer to this regime, while a tabular
prior over engineered features does. \emph{Pre-season covariates}: last season's EO, the only satellite
information that exists before planting, does not help. Adding the seven
scalars of year $Y{-}1$ leaves the GBM (0.693 $\to$ 0.684, $p{=}0.25$),
TabPFN (0.664 $\to$ 0.665), and Chronos-2 (0.664 $\to$ 0.665 as past
covariates, 0.690 when lagged as a known covariate) unchanged or worse, with
no consistent gain by region or after a bad year (appendix): before the
season, the history-only setting gives up little.

\begin{table}[t]
  \centering
  \small
  \caption{\textbf{RQ5: adaptation and covariates} (relMAE, one-step; lower is
  better). $p$: series-block bootstrap against the fine-tuned model.}
  \label{tab:rq5}
  \begin{tabular}{lr r}
    \toprule
    Configuration & relMAE & $p$ \\
    \midrule
    TabPFN-2 $+$ EO covariates (lead~0)   & \textbf{0.632} & 0.004 \\
    Bolt small, fine-tuned (history only) & 0.653 & --- \\
    GBM $+$ EO covariates (lead~0)        & 0.657 & 0.53 \\
    GBM $+$ EO of $Y{-}1$ (pre-season)     & 0.684 & ${<}0.001$ \\
    Chronos-2 (univariate)                & 0.664 & ${<}0.001$ \\
    Chronos-2 $+$ EO covariates           & 0.675--0.694 & ${<}0.001$ \\
    \bottomrule
  \end{tabular}
\end{table}

\begin{takeawaybox}{Takeaway (RQ5)}
Thirty minutes of fine-tuning gives the best history-only model, but in
season a tabular foundation model with satellite covariates is best overall
and zero-shot covariate conditioning fails: covariates pay off through
engineered features, not through frozen time-series interfaces.
\end{takeawaybox}

\section{Discussion and Limitations}
\label{sec:discussion}

\paragraph{Why does a generic model win here?} Part of the answer is that
annual series are represented in large pretraining corpora, so short trended
yearly data is partially in-distribution. The rest is consistent with the
locality--globality account~\citep{montero2021global}: with $\le$23 points
per series, local fitting is variance-dominated, and the TSFM brings a
strong prior over shapes. TabPFN's parity points the same way: a pretrained
prior, tabular or temporal, is what the from-scratch models lack. The
series-type analysis of
Section~\ref{sec:main-results} locates the gain on volatile,
weakly trended series; it is absent on smooth trending ones.

\paragraph{Contamination.} The Chronos-Bolt checkpoints (2024) predate the
public release of the harmonized HarvestStat-Africa archive (2025), so the
scale trend cannot be driven by contamination from this compilation.
Upstream sources (FEWS~NET extracts and national statistics) were public
earlier, so we do not claim the models have never seen a yield statistic.
Chronos-2, Moirai-2, and TimesFM-2.5 are 2025 releases: their agreement with
the pre-release Bolt base model (all within 0.006 relMAE) is consistent with
a real effect, but contamination cannot be ruled out for them.

\paragraph{Limitations.} (i) \emph{Scope}: the evidence covers maize,
sorghum, and millet in 15 countries, one-step ahead; we have no evidence for
other crops, countries, or kinds of official statistics and do not claim it.
We forecast yield only; early warning ultimately needs production (area
$\times$ yield), and area forecasting is future work.
(ii) \emph{Baseline strength}: conclusions are limited to the alternatives
we evaluated. Tuning narrows but does not close the GBM gap, and TabPFN, a
stronger feature-based model, does close it; we ran its openly licensed version~2 at
defaults, one-step only (newer releases are non-commercial).
(iii) \emph{Covariates}: the within-season extension uses season-aggregate
scalars only; richer intra-season sequences and other covariate-capable
TSFMs remain untested.
(iv) \emph{Measurement}: all metrics measure agreement with official
estimates, which can be biased, not with true yields. Figures from previous
years sometimes replace unobserved statistics
\citep{lee2025harveststat,carletto2017tragedy}, which rewards
trend-following forecasters; excluding flagged points and perfectly linear
runs leaves every ranking intact (appendix).
(v) \emph{Selection}: test points require an observed yield in $Y$, so
series that stop reporting (bounded in Section~\ref{sec:badyear}) are
excluded, and the $\ge$8-observation rule restricts the benchmark to
better-covered units; the sparsest series (3--7 observations) are untested.
(vi) \emph{Preprocessing}: interior gaps are interpolated for TSFM contexts
and the auto-selected baselines (34\% of contexts); ablating this changes no
ranking (appendix). Only one fine-tuning recipe was explored.

\begin{takeawaybox}{Final takeaway}
On annual, short, sparse official yield estimates, a frozen pretrained
checkpoint given only the series' own history is a defensible pre-season
default among the alternatives a small team can build. Its boundaries are
clear: the margin is small, TabPFN on lag features matches it, and beyond
one year and with in-season covariates feature-based models hold the edge.
Use it as one input to analysts, not as a substitute for monitoring.
\end{takeawaybox}

\section{Social Impact and Facilitation of Follow-Up Work}
\label{sec:impact}

For food-security practice, the reading is practical: where the current
pre-season reference is climatology or an untuned local model, a frozen
pretrained checkpoint given the series' own history is a reasonable default
for next-harvest outlooks of these three crops and for flagging elevated
risk of a bottom-quintile season, as one input among those an analyst
weighs. It needs no training pipeline and runs on a laptop CPU in minutes
for an entire country. The negative results are just as practical: alerts at
a realistic budget are wrong more often than right, multi-year outlooks and
in-season covariate use still call for feature-based tools, and nothing here
substitutes for within-season satellite monitoring. We release the frozen
protocol, all runner scripts, and per-point predictions and quantiles for
every model, enabling exact reproduction and extension to other crops and
countries.

\section{Conclusion}
\label{sec:conclusion}

On official subnational yield estimates for maize, sorghum, and millet in 15
Sub-Saharan countries, frozen zero-shot foundation models from three independent families rank first on typical error one year ahead: MAE 0.235\,t/ha for the 205M Chronos-Bolt model against 0.243 (Theta) and 0.246
(tuned GBM). The margin is small, significant against the best local model but not against the tuned GBM, and TabPFN on engineered lag features matches it. On RMSE the lead holds for maize but not for sorghum or millet. A lightly
fine-tuned 48M checkpoint is the best history-only model (MAE 0.233, RMSE 0.381\,t/ha), and the 205M model is the best-ranked detector of bottom-quintile harvests among units that keep reporting. The advantage
disappears beyond one year and in season, where TabPFN with satellite covariates is best overall (MAE 0.226). Next steps: stronger global models, production (area $\times$ yield), richer intra-season covariates, and the 3--7-observation regime.

\section*{Acknowledgments}

This research was supported by B Medical Systems.

\bibliography{references}


\clearpage
\appendix
\setcounter{secnumdepth}{2}

\section{Metric Definitions}
\label{app:metrics}
Test points are indexed $i=1,\dots,N$ ($N{=}4{,}152$), each with observed
yield $y_i$, model forecast $\hat y_i$, and full-history climatology forecast
$c_i$; $S$ denotes the set of series. Headline numbers use \emph{test-point}
(pooled) weighting,
\[
  \mathrm{relMAE} \;=\; \frac{\sum_i |\hat y_i - y_i|}{\sum_i |c_i - y_i|},
\]
a ratio of two mean absolute errors (the common $1/N$ cancels); values below
$1$ beat climatology. Grouped by year or series, this equals a weighted
average of per-group ratios, weighted by each group's share of points, so
complete years carry more of the pooled figure. The \emph{per-series}
weighting instead gives each series equal weight,
\[
  \mathrm{relMAE}_{\mathrm{series}} \;=\; \frac{1}{|S|}\sum_{s\in S}
  \frac{\sum_{i\in s}|\hat y_i - y_i|}{\sum_{i\in s}|c_i - y_i|}.
\]
relCRPS uses the same two forms with the CRPS in place of $|\hat y_i-y_i|$;
the CRPS of a nine-decile forecast is approximated by the mean pinball loss
$\rho_q(y,\hat q)=q\,(y-\hat q)^{+}+(1-q)\,(\hat q-y)^{+}$ over
$q\in\{0.1,\dots,0.9\}$. MASE replaces the climatology denominator with the
in-sample naive scale, and is reported under both weightings. In absolute
units (t/ha),
\[
  \mathrm{MAE}=\frac{1}{N}\sum_i|\hat y_i-y_i|,\qquad
  \mathrm{RMSE}=\Big(\frac{1}{N}\sum_i(\hat y_i-y_i)^2\Big)^{1/2},
\]
and $\mathrm{relRMSE}$ divides the model's RMSE by that of climatology on
the same points. MAE is the primary metric because it is robust to outliers
in administrative estimates; RMSE incorporates both bias and variance and
weights large misses more heavily, so the two can rank models differently
(Table~\ref{tab:percrop}). Every forecast, point or quantile, is clipped at
zero before scoring.

\paragraph{Baseline definitions.} \emph{Naive} is the last observed value of
the series (not necessarily year $Y{-}1$ when the series has gaps). The
\emph{5-year mean} is the mean of the last five \emph{observed} values. The
probabilistic naive forecast is the last value plus the empirical quantiles
of the differences between consecutive observed values. A
\emph{unit-season} is one administrative unit $\times$ crop $\times$ season
$\times$ harvest year, i.e., one test point. The \emph{base rate} of the
bad-year event is the share of test unit-seasons whose observed yield falls
below the threshold (0.218); it fixes the alert budget and does not enter
the AUC.

\section{Test-Set Composition by Year}
\label{app:attrition}

The rolling origin issues one forecast per series and year over 2019--2024,
but the test set is far from uniform across those years: a unit contributes a
test point for year $Y$ only if its official statistic for $Y$ has been
reported and harmonized into the archive. Because recent years are the most
affected by reporting lag and attrition, the number of test points falls
steadily toward the end of the window (Table~\ref{tab:attrition}): from 960 in
2019 to 247 in 2024, a 74\% drop, with the count of reporting countries
shrinking from 15 to 5 and millet dropping out entirely in 2024.

\begin{table}[h]
  \caption{Test points by year (one-step). Later years are progressively
  sparser and more geographically concentrated, an artifact of reporting lag,
  not of the protocol. The two earliest years carry 46\% of all test points;
  headline metrics therefore pool across years (test-point weighting), and we
  report per-series (macro) weighting alongside to prevent the data-rich early
  years from dominating.}
  \label{tab:attrition}
  \centering
  \footnotesize
  \setlength{\tabcolsep}{5pt}
  \begin{tabular}{lrrrr}
    \toprule
    Year & Test points & \% of total & Countries & Crops \\
    \midrule
    2019 & 960 & 23.1 & 15 & 3 \\
    2020 & 953 & 23.0 & 15 & 3 \\
    2021 & 771 & 18.6 & 13 & 3 \\
    2022 & 646 & 15.6 & 14 & 3 \\
    2023 & 575 & 13.8 & 9  & 3 \\
    2024 & 247 & 5.9  & 5  & 2 \\
    \midrule
    Total & 4{,}152 & 100.0 & 15 & 3 \\
    \bottomrule
  \end{tabular}
\end{table}

\section{All Models and Checkpoints}
\label{app:allmodels}

\begin{figure*}[t]
  \centering
  \includegraphics[width=0.8\textwidth]{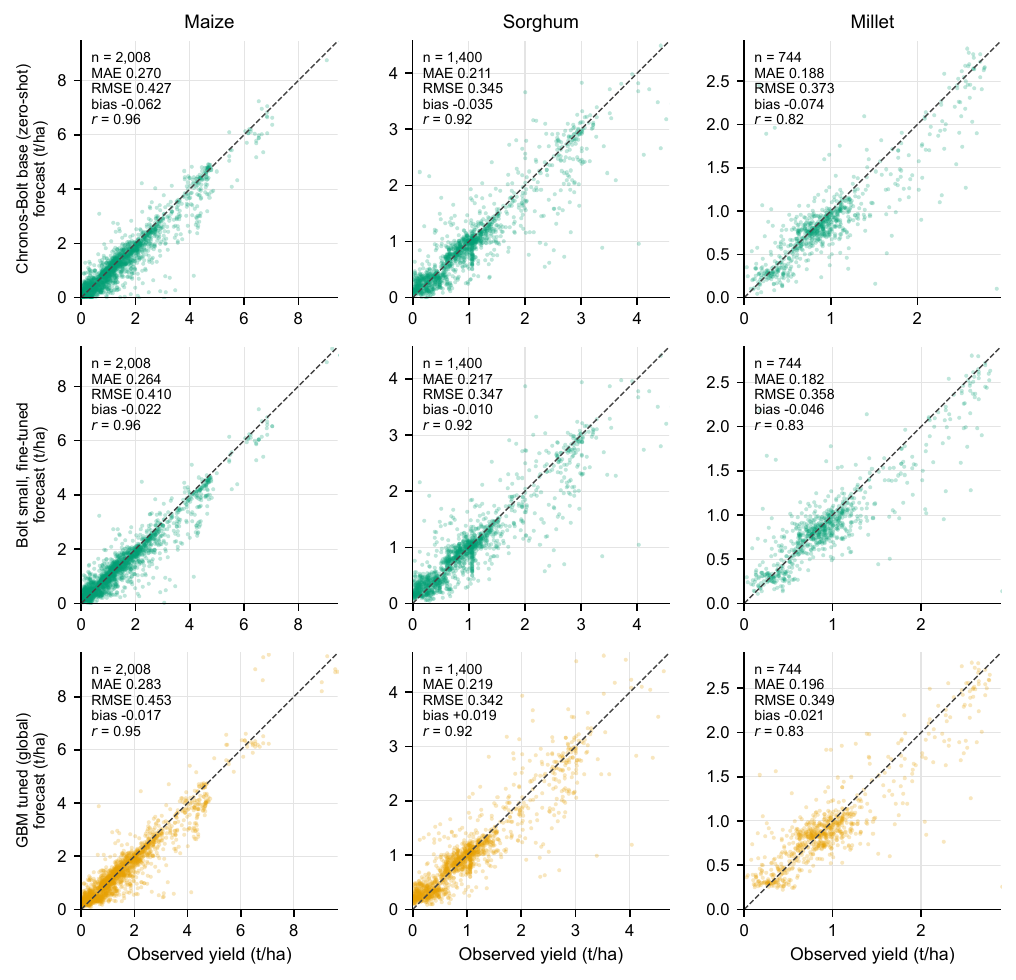}
  \caption{Forecast vs.\ observed yield (one-step, 2019--2024) per crop for
  the best zero-shot model, the fine-tuned model, and the tuned GBM. The
  dashed line is 1:1; bias is mean forecast minus observed. All three
  compress the range: very high observed yields are under-forecast.}
  \label{fig:onetoone}
\end{figure*}

Table~\ref{tab:allmodels} reports every model and every TSFM checkpoint
evaluated, including those discussed only in the text of the main paper
(Chronos-Bolt tiny and mini, the Moirai-1.1 sweep), with absolute errors and
bad-year detection scores. Figure~\ref{fig:onetoone} plots forecasts against
observed yields per crop.

\begin{table*}[t]
  \caption{All models, pooled over 4{,}152 one-step test points. MAE and RMSE
  in t/ha; relMAE, relRMSE, relCRPS relative to climatology; AUC of bad-year
  detection (raw event, base rate 0.218); P$=$R: precision (equal to recall)
  at the fixed alert budget of 21.8\% flagged. Bold = column best; ``---'':
  the model issues no quantile forecast.}
  \label{tab:allmodels}
  \centering
  \footnotesize
  \begin{tabular}{lccccccc}
    \toprule
    Model & relMAE & MAE & RMSE & relRMSE & relCRPS & AUC & P$=$R \\
    \midrule
    Climatology & 1.000 & 0.357 & 0.554 & 1.000 & 1.000 & 0.508 & --- \\
    Naive (last value) & 0.708 & 0.253 & 0.418 & 0.753 & 0.767 & 0.718 & 0.420 \\
    5-year mean & 0.749 & 0.268 & 0.418 & 0.754 & --- & --- & --- \\
    Linear trend & 0.773 & 0.276 & 0.418 & 0.755 & --- & --- & --- \\
    SES & 0.689 & 0.246 & 0.399 & 0.720 & 0.707 & 0.727 & 0.402 \\
    Damped Holt & 0.731 & 0.261 & 0.417 & 0.752 & --- & --- & --- \\
    Random walk + drift & 0.743 & 0.266 & 0.431 & 0.778 & --- & --- & --- \\
    Theta & 0.679 & 0.243 & 0.392 & 0.708 & --- & --- & --- \\
    Combination & 0.684 & 0.244 & 0.394 & 0.710 & --- & --- & --- \\
    AutoETS & 0.704 & 0.252 & 0.411 & 0.742 & --- & --- & --- \\
    AutoARIMA & 0.720 & 0.257 & 0.413 & 0.745 & --- & --- & --- \\
    AutoTheta & 0.707 & 0.253 & 0.405 & 0.731 & --- & --- & --- \\
    GBM (global) & 0.693 & 0.248 & 0.403 & 0.727 & 0.682 & 0.720 & 0.436 \\
    GBM tuned (global) & 0.688 & 0.246 & 0.401 & 0.723 & --- & --- & --- \\
    TabPFN-2 (global) & 0.664 & 0.237 & 0.400 & 0.721 & \textbf{0.674} & 0.733 & \textbf{0.441} \\
    DeepAR (global) & 0.795 & 0.284 & 0.428 & 0.772 & 0.805 & 0.666 & 0.374 \\
    \midrule
    Chronos-Bolt tiny (9M) & 0.685 & 0.245 & 0.403 & 0.728 & 0.696 & 0.733 & 0.424 \\
    Chronos-Bolt mini (21M) & 0.676 & 0.242 & 0.399 & 0.719 & 0.688 & 0.737 & \textbf{0.441} \\
    Chronos-Bolt small (48M) & 0.673 & 0.241 & 0.398 & 0.718 & 0.690 & 0.739 & 0.437 \\
    Chronos-Bolt base (205M) & 0.658 & 0.235 & 0.391 & 0.706 & \textbf{0.674} & \textbf{0.742} & 0.433 \\
    Chronos-2 (120M) & 0.664 & 0.237 & 0.396 & 0.714 & 0.680 & 0.740 & 0.433 \\
    Moirai-1.1 small (14M) & 0.701 & 0.250 & 0.405 & 0.730 & 0.725 & 0.685 & 0.410 \\
    Moirai-1.1 base (91M) & 0.678 & 0.242 & 0.401 & 0.723 & 0.699 & 0.703 & 0.416 \\
    Moirai-1.1 large (311M) & 0.690 & 0.247 & 0.404 & 0.728 & 0.708 & 0.695 & 0.399 \\
    Moirai-2 & 0.660 & 0.236 & 0.388 & 0.701 & 0.675 & 0.712 & 0.424 \\
    TimesFM-2.5 (200M) & 0.660 & 0.236 & 0.389 & 0.702 & 0.677 & 0.738 & 0.431 \\
    \midrule
    Bolt small, fine-tuned & \textbf{0.653} & \textbf{0.233} & \textbf{0.381} & \textbf{0.687} & 0.679 & 0.727 & 0.421 \\
    \bottomrule

  \end{tabular}
\end{table*}

\begin{figure}[t]
  \centering
  \includegraphics[width=0.98\columnwidth]{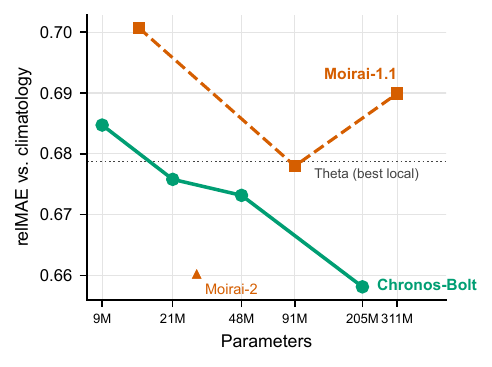}
  \caption{Scale is not the whole story. Chronos-Bolt relMAE falls
  monotonically with parameter count, but Moirai-1.1 peaks at base and
  regresses at large, and Moirai-2 (triangle) beats every Moirai-1.1 size.
  The dotted line marks Theta, the best specialized model.}
  \label{fig:scaleapp}
\end{figure}

\section{Per-Crop Results}
\label{app:percrop}

\begin{table*}[t]
  \caption{Per-crop results for all models (2{,}008 maize, 1{,}400 sorghum,
  744 millet test points; mean observed yield 1.52 / 1.04 / 0.98\,t/ha). RMSE
  in t/ha; bold = column best. Zero-shot TSFMs lead the time-series
  baselines on relMAE for every crop; TabPFN is best on relMAE for millet and
  on RMSE for sorghum, the tuned GBM on RMSE for millet.}
  \label{tab:percrop}
  \centering
  \footnotesize
  \setlength{\tabcolsep}{4pt}
  \begin{tabular}{lccccccccc}
    \toprule
    & \multicolumn{3}{c}{Maize} & \multicolumn{3}{c}{Sorghum} & \multicolumn{3}{c}{Millet} \\
    \cmidrule(lr){2-4}\cmidrule(lr){5-7}\cmidrule(lr){8-10}
    Model & relMAE & RMSE & relRMSE & relMAE & RMSE & relRMSE & relMAE & RMSE & relRMSE \\
    \midrule
    Climatology & 1.000 & 0.632 & 1.000 & 1.000 & 0.466 & 1.000 & 1.000 & 0.476 & 1.000 \\
    Naive (last value) & 0.683 & 0.456 & 0.722 & 0.777 & 0.388 & 0.831 & 0.665 & 0.359 & 0.754 \\
    5-year mean & 0.722 & 0.450 & 0.712 & 0.789 & 0.383 & 0.820 & 0.770 & 0.391 & 0.822 \\
    Linear trend & 0.752 & 0.454 & 0.718 & 0.801 & 0.374 & 0.802 & 0.797 & 0.396 & 0.831 \\
    SES & 0.657 & 0.421 & 0.667 & 0.748 & 0.372 & 0.797 & 0.693 & 0.386 & 0.811 \\
    Damped Holt & 0.696 & 0.442 & 0.699 & 0.791 & 0.378 & 0.811 & 0.745 & 0.417 & 0.877 \\
    Random walk + drift & 0.716 & 0.471 & 0.746 & 0.816 & 0.402 & 0.861 & 0.700 & 0.369 & 0.775 \\
    Theta & 0.651 & 0.421 & 0.665 & 0.736 & 0.365 & 0.783 & 0.673 & 0.361 & 0.758 \\
    Combination & 0.653 & 0.418 & 0.662 & 0.742 & 0.364 & 0.780 & 0.685 & 0.379 & 0.796 \\
    AutoETS & 0.679 & 0.441 & 0.697 & 0.750 & 0.371 & 0.795 & 0.707 & 0.400 & 0.840 \\
    AutoARIMA & 0.695 & 0.442 & 0.699 & 0.762 & 0.378 & 0.810 & 0.735 & 0.395 & 0.829 \\
    AutoTheta & 0.684 & 0.432 & 0.684 & 0.753 & 0.369 & 0.790 & 0.703 & 0.395 & 0.831 \\
    GBM (global) & 0.682 & 0.454 & 0.719 & 0.714 & 0.345 & 0.740 & 0.691 & 0.352 & 0.740 \\
    GBM tuned (global) & 0.678 & 0.453 & 0.717 & 0.709 & 0.342 & 0.732 & 0.682 & \textbf{0.349} & \textbf{0.734} \\
    TabPFN-2 (global) & 0.663 & 0.451 & 0.714 & 0.684 & \textbf{0.338} & \textbf{0.725} & \textbf{0.631} & 0.356 & 0.748 \\
    DeepAR (global) & 0.780 & 0.471 & 0.746 & 0.849 & 0.383 & 0.820 & 0.745 & 0.383 & 0.805 \\
    \midrule
    Chronos-Bolt tiny (9M) & 0.672 & 0.439 & 0.695 & 0.716 & 0.360 & 0.772 & 0.670 & 0.379 & 0.796 \\
    Chronos-Bolt mini (21M) & 0.662 & 0.432 & 0.684 & 0.708 & 0.356 & 0.763 & 0.663 & 0.379 & 0.795 \\
    Chronos-Bolt small (48M) & 0.658 & 0.432 & 0.684 & 0.706 & 0.354 & 0.759 & 0.666 & 0.379 & 0.796 \\
    Chronos-Bolt base (205M) & 0.646 & 0.427 & 0.675 & \textbf{0.683} & 0.345 & 0.741 & 0.654 & 0.373 & 0.783 \\
    Chronos-2 (120M) & 0.646 & 0.427 & 0.676 & 0.703 & 0.354 & 0.758 & 0.653 & 0.382 & 0.802 \\
    Moirai-1.1 small (14M) & 0.673 & 0.435 & 0.688 & 0.769 & 0.371 & 0.795 & 0.671 & 0.380 & 0.798 \\
    Moirai-1.1 base (91M) & 0.657 & 0.430 & 0.680 & 0.733 & 0.368 & 0.789 & 0.649 & 0.377 & 0.793 \\
    Moirai-1.1 large (311M) & 0.673 & 0.435 & 0.688 & 0.735 & 0.363 & 0.778 & 0.664 & 0.389 & 0.818 \\
    Moirai-2 & 0.640 & 0.418 & 0.662 & 0.707 & 0.351 & 0.752 & 0.645 & 0.372 & 0.781 \\
    TimesFM-2.5 (200M) & 0.638 & 0.418 & 0.662 & 0.704 & 0.351 & 0.752 & 0.653 & 0.375 & 0.787 \\
    \midrule
    Bolt small, fine-tuned & \textbf{0.632} & \textbf{0.410} & \textbf{0.649} & 0.703 & 0.347 & 0.743 & 0.632 & 0.358 & 0.751 \\
    \bottomrule

  \end{tabular}
\end{table*}

Bad-year detection AUC per crop (raw definition; maize / sorghum / millet):
Chronos-Bolt base 0.747 / 0.728 / 0.743; Chronos-2 0.745 / 0.727 / 0.733;
TimesFM-2.5 0.745 / 0.717 / 0.748; fine-tuned Bolt 0.746 / 0.694 / 0.727;
Moirai-2 0.725 / 0.684 / 0.711; SES 0.727 / 0.716 / 0.720; GBM 0.729 /
0.704 / 0.679; naive 0.722 / 0.703 / 0.708.

\section{Per-Country Results}
\label{app:percountry}

\begin{table*}[t]
  \caption{Per-country relMAE vs.\ climatology (one-step, 2019--2024) for
  the models of the main table; bold = row best. Values above 1 indicate
  that within-country pooled error exceeds climatology there (small panels
  are noisy; Niger has only 7 test points). Abbreviations: Comb.\
  combination; A-: auto-selected; GBM-t: tuned GBM; Bolt-s/-b: Chronos-Bolt
  small/base; Chr-2: Chronos-2; TFM-2.5: TimesFM-2.5; Bolt-FT: fine-tuned
  Bolt small.}
  \label{tab:percountry}
  \centering
  \scriptsize
  \setlength{\tabcolsep}{3pt}
  \begin{tabular}{lrccccccccccccccccc}
    \toprule
    Country & $n$ & Naive & SES & Theta & Comb. & A-ETS & A-ARIMA & A-Theta & GBM & GBM-t & TabPFN & DeepAR & Bolt-s & Bolt-b & Chr-2 & Moirai-2 & TFM-2.5 & Bolt-FT \\
    \midrule
    Benin & 658 & 0.94 & 0.95 & 0.93 & 0.97 & 0.97 & 1.00 & 1.02 & 0.85 & 0.85 & 0.91 & 1.25 & \textbf{0.83} & 0.84 & 0.84 & 0.89 & 0.89 & 0.88 \\
    Burkina Faso & 625 & 1.14 & 1.00 & 1.01 & 1.00 & 1.00 & 1.05 & 1.03 & 0.98 & 0.97 & 0.99 & 1.05 & 0.95 & 0.95 & 0.95 & 0.98 & 0.94 & \textbf{0.93} \\
    Ethiopia & 390 & \textbf{0.31} & 0.34 & 0.33 & 0.34 & 0.34 & 0.33 & 0.35 & 0.38 & 0.37 & 0.32 & 0.52 & 0.36 & 0.33 & 0.34 & 0.33 & 0.36 & 0.33 \\
    Ghana & 116 & 0.52 & 0.55 & 0.53 & 0.54 & 0.60 & 0.63 & 0.55 & 0.50 & \textbf{0.50} & 0.51 & 0.55 & 0.59 & 0.57 & 0.60 & 0.55 & 0.58 & 0.58 \\
    Kenya & 400 & 1.12 & 1.05 & 1.06 & 1.03 & 1.08 & 1.09 & 1.06 & 0.98 & 0.97 & 0.98 & 1.05 & 1.02 & 1.04 & 1.04 & 1.01 & 0.99 & \textbf{0.97} \\
    Lesotho & 84 & 1.31 & 1.04 & 1.10 & 1.06 & 1.02 & \textbf{1.01} & 1.05 & 1.04 & 1.03 & 1.01 & 1.06 & 1.08 & 1.04 & 1.06 & 1.11 & 1.06 & 1.07 \\
    Malawi & 121 & 0.66 & 0.74 & 0.66 & 0.68 & 0.72 & 0.75 & \textbf{0.64} & 0.73 & 0.71 & 0.67 & 0.65 & 0.76 & 0.75 & 0.76 & 0.70 & 0.68 & 0.69 \\
    Mali & 80 & 1.17 & 0.98 & 1.15 & 1.07 & 1.22 & 1.23 & 1.35 & 1.02 & 1.00 & 1.00 & 1.38 & 0.94 & 0.90 & 0.89 & 0.86 & \textbf{0.83} & 0.86 \\
    Mozambique & 117 & 0.75 & 1.03 & 0.99 & 1.03 & 1.01 & 0.96 & 0.99 & 0.90 & 0.88 & 0.83 & 0.96 & 0.80 & 0.80 & 0.84 & \textbf{0.74} & 0.81 & 0.84 \\
    Niger & 7 & \textbf{1.17} & 1.38 & 1.35 & 1.39 & 1.38 & 1.59 & 1.44 & 1.18 & 1.20 & 1.44 & 1.34 & 1.17 & 1.19 & 1.25 & 1.25 & 1.20 & 1.24 \\
    Nigeria & 390 & \textbf{0.18} & 0.26 & 0.26 & 0.27 & 0.28 & 0.35 & 0.29 & 0.31 & 0.31 & 0.22 & 0.51 & 0.28 & 0.27 & 0.25 & 0.26 & 0.26 & 0.25 \\
    Somalia & 770 & 1.09 & 0.95 & 0.93 & 0.93 & 0.95 & 1.00 & 0.97 & 0.92 & 0.92 & \textbf{0.88} & 1.00 & 0.92 & 0.92 & 0.93 & 0.93 & 0.93 & 0.96 \\
    South Africa & 90 & 0.59 & 0.59 & 0.53 & 0.54 & 0.67 & 0.63 & 0.59 & 0.84 & 0.86 & 0.85 & 0.64 & 0.60 & 0.56 & 0.54 & 0.55 & \textbf{0.52} & 0.55 \\
    Sudan & 184 & 1.00 & 1.03 & 1.02 & 1.03 & 1.03 & 1.04 & 1.05 & 0.97 & 0.95 & 0.94 & 0.93 & 0.93 & 0.92 & 0.94 & 0.95 & 0.91 & \textbf{0.91} \\
    Zimbabwe & 120 & 1.39 & 1.03 & 1.03 & 1.02 & 1.04 & 1.03 & 1.01 & 1.07 & 1.06 & 1.10 & \textbf{0.93} & 1.06 & 1.03 & 1.05 & 1.06 & 1.01 & 1.04 \\
    \midrule
    Pooled & 4152 & 0.71 & 0.69 & 0.68 & 0.68 & 0.70 & 0.72 & 0.71 & 0.69 & 0.69 & 0.66 & 0.80 & 0.67 & 0.66 & 0.66 & 0.66 & 0.66 & 0.65 \\
    \bottomrule
  \end{tabular}

\end{table*}

\begin{table}[tp]
  \caption{relMAE by country $\times$ crop for the leading models (bold =
  row best). GBM-t: tuned GBM; Bolt-b: Chronos-Bolt base; FT: fine-tuned
  Bolt small.}
  \label{tab:countrycrop}
  \centering
  \scriptsize
  \setlength{\tabcolsep}{2pt}
  \begin{tabular}{llrccccccc}
    \toprule
    Country & Crop & $n$ & Theta & GBM & GBM-t & Bolt-b & Moirai-2 & TFM-2.5 & FT \\
    \midrule
    Benin & Maize & 380 & 0.995 & 0.885 & 0.883 & \textbf{0.857} & 0.906 & 0.915 & 0.898 \\
    Benin & Millet & 81 & 0.813 & 0.753 & \textbf{0.746} & 0.810 & 0.791 & 0.799 & 0.771 \\
    Benin & Sorghum & 197 & 0.861 & 0.818 & 0.835 & \textbf{0.804} & 0.915 & 0.876 & 0.888 \\
    Burkina Faso & Maize & 207 & 0.965 & 1.006 & 0.993 & 0.947 & 0.964 & 0.937 & \textbf{0.929} \\
    Burkina Faso & Millet & 209 & 1.027 & 1.012 & 1.015 & 0.956 & 1.050 & \textbf{0.951} & \textbf{0.950} \\
    Burkina Faso & Sorghum & 209 & 1.032 & 0.931 & \textbf{0.921} & 0.945 & 0.924 & \textbf{0.921} & 0.922 \\
    Ethiopia & Maize & 184 & \textbf{0.321} & 0.400 & 0.399 & 0.331 & 0.331 & 0.356 & 0.328 \\
    Ethiopia & Millet & 59 & 0.255 & 0.300 & 0.284 & 0.259 & 0.263 & 0.301 & \textbf{0.255} \\
    Ethiopia & Sorghum & 147 & 0.365 & 0.366 & 0.357 & \textbf{0.352} & 0.358 & 0.379 & 0.353 \\
    Ghana & Maize & 64 & 0.466 & 0.465 & \textbf{0.450} & 0.522 & 0.527 & 0.495 & 0.538 \\
    Ghana & Millet & 20 & \textbf{0.541} & 0.565 & 0.588 & 0.783 & \textbf{0.542} & 0.783 & 0.657 \\
    Ghana & Sorghum & 32 & 0.693 & 0.561 & \textbf{0.558} & 0.565 & 0.615 & 0.676 & 0.637 \\
    Kenya & Maize & 266 & 1.070 & 1.001 & 0.998 & 1.079 & 1.031 & 1.011 & \textbf{0.987} \\
    Kenya & Millet & 58 & 0.901 & 0.950 & 0.908 & 0.856 & 0.826 & 0.855 & \textbf{0.802} \\
    Kenya & Sorghum & 76 & 1.086 & 0.912 & \textbf{0.898} & 0.986 & 1.028 & 1.000 & 0.994 \\
    Lesotho & Maize & 43 & 1.144 & 1.030 & \textbf{1.011} & 1.034 & 1.133 & 1.067 & 1.043 \\
    Lesotho & Sorghum & 41 & 1.051 & 1.050 & 1.061 & 1.045 & 1.070 & \textbf{1.044} & 1.104 \\
    Malawi & Maize & 46 & \textbf{0.659} & 0.763 & 0.751 & 0.820 & 0.672 & 0.697 & 0.727 \\
    Malawi & Millet & 38 & \textbf{0.730} & 0.805 & 0.782 & 0.794 & 0.818 & 0.774 & 0.746 \\
    Malawi & Sorghum & 37 & 0.589 & 0.598 & 0.586 & 0.576 & 0.654 & 0.591 & \textbf{0.570} \\
    Mali & Maize & 24 & 1.396 & 0.983 & 0.970 & 0.982 & 0.908 & \textbf{0.835} & 0.894 \\
    Mali & Millet & 28 & 0.948 & 1.385 & 1.344 & \textbf{0.895} & 0.907 & 0.942 & 0.978 \\
    Mali & Sorghum & 28 & 0.735 & 0.878 & 0.861 & \textbf{0.712} & 0.730 & 0.751 & 0.732 \\
    Mozambique & Maize & 40 & 1.015 & 0.979 & 0.945 & 0.948 & \textbf{0.905} & 0.935 & 0.929 \\
    Mozambique & Millet & 37 & 1.142 & 0.970 & 0.941 & 0.887 & \textbf{0.779} & 0.884 & 0.894 \\
    Mozambique & Sorghum & 40 & 0.803 & 0.775 & 0.767 & 0.595 & \textbf{0.572} & 0.635 & 0.705 \\
    Niger & Millet & 4 & 1.115 & \textbf{1.051} & 1.061 & 1.122 & 1.215 & 1.185 & 1.154 \\
    Niger & Sorghum & 3 & 1.627 & 1.322 & 1.365 & 1.267 & 1.289 & \textbf{1.208} & 1.338 \\
    Nigeria & Maize & 185 & \textbf{0.240} & 0.266 & 0.261 & 0.259 & 0.259 & 0.252 & 0.242 \\
    Nigeria & Millet & 100 & 0.283 & 0.359 & 0.381 & 0.290 & \textbf{0.221} & 0.229 & 0.280 \\
    Nigeria & Sorghum & 105 & 0.306 & 0.376 & 0.389 & 0.283 & 0.289 & 0.310 & \textbf{0.262} \\
    Somalia & Maize & 475 & 0.943 & 0.914 & \textbf{0.908} & 0.930 & 0.940 & 0.941 & 0.957 \\
    Somalia & Sorghum & 295 & \textbf{0.906} & 0.948 & 0.938 & 0.907 & 0.914 & 0.913 & 0.973 \\
    South Africa & Maize & 54 & 0.366 & 0.741 & 0.762 & 0.422 & 0.388 & \textbf{0.362} & 0.394 \\
    South Africa & Sorghum & 36 & 0.927 & 1.082 & 1.081 & \textbf{0.884} & 0.937 & 0.911 & 0.905 \\
    Sudan & Millet & 70 & 0.815 & 0.849 & 0.814 & 0.802 & 0.820 & 0.805 & \textbf{0.762} \\
    Sudan & Sorghum & 114 & 1.173 & 1.063 & 1.056 & 1.004 & 1.048 & \textbf{0.995} & 1.012 \\
    Zimbabwe & Maize & 40 & 1.028 & 1.172 & 1.113 & 1.038 & 1.034 & \textbf{1.016} & 1.044 \\
    Zimbabwe & Millet & 40 & 1.020 & \textbf{0.943} & 0.987 & 0.981 & 1.091 & 0.971 & 0.987 \\
    Zimbabwe & Sorghum & 40 & 1.051 & \textbf{0.973} & 1.000 & 1.053 & 1.100 & 1.013 & 1.050 \\
    \bottomrule

  \end{tabular}
\end{table}

\paragraph{Partial pooling.} Per-country win counts treat a country with 7
test points like one with 770. We instead fit a linear mixed model to the
per-point gain of a TSFM over a baseline, $g_i = |\hat y_i^{\mathrm{base}} -
y_i| - |\hat y_i^{\mathrm{TSFM}} - y_i|$, with a country random intercept
and a series variance component (REML). In scale-free units (per cent of
the series' mean yield), the pooled gain over the tuned GBM is $+3.1$ points
for Chronos-Bolt base ($z{=}2.3$), $+2.9$ for Moirai-2 ($z{=}1.9$), and
$+2.7$ for TimesFM-2.5 ($z{=}2.8$); over Theta, $+2.7$ ($z{=}2.3$), $+2.5$
($z{=}2.0$), and $+2.6$ ($z{=}2.5$). The shrunken country effect is positive
in 15 of 15 countries in all six comparisons. In absolute units the gain of
Chronos-Bolt base over the tuned GBM is $+22$\,kg/ha ($z{=}1.1$, not
significant; positive in 11 of 15 countries, negative in Ghana, Kenya,
Malawi, and Somalia) and over Theta $+8$\,kg/ha ($z{=}1.2$; 10 of 15). The
absolute figure is driven by high-yield South Africa, which alone accounts
for 60\% of the summed absolute gain over the tuned GBM (the raw mean gain
is $+11$\,kg/ha, and $+4$\,kg/ha without it). The advantage is
systematic in relative terms and small in absolute terms. By country
$\times$ crop (Table~\ref{tab:countrycrop}), Chronos-Bolt base has lower
relMAE than the tuned GBM in 25 of 40 cells and than Theta in 26 of 40.

\paragraph{Why countries differ: the type of series.} Adding standardized
context descriptors to the mixed model (year-to-year volatility, i.e., mean
absolute first difference over mean yield; $R^2$ of a linear trend; number
of observations; gap fraction), volatility is the main driver of the gain of
Chronos-Bolt base ($z{=}4.3$ vs.\ Theta, $z{=}3.8$ vs.\ the tuned GBM). Once
it is controlled, the between-country standard deviation of the gain vs.\
Theta falls from 2.2 points to zero, and vs.\ the tuned GBM from 3.4 to 2.0
(a two-thirds reduction in variance); against the GBM the number of
observations also matters ($z{=}2.4$: the TSFM gains more on longer series,
and the GBM's pooling across series helps on short ones such as Kenya's,
median 9 observations). As a descriptive illustration, we call a context
\emph{smooth-trending} when its trend $R^2\ge 0.3$ and its volatility is
$\le 0.2$ (794 test points: 77\% of Ethiopia's, 56\% of Ghana's, 3\% of
Burkina Faso's), and \emph{noisy or flat} when its trend $R^2<0.2$ (2{,}615
points: 85\% of Burkina Faso's, 65\% of Benin's). On smooth-trending
contexts trend extrapolation is hard to beat (relMAE: Theta 0.332,
Chronos-Bolt base 0.339, GBM 0.400); on noisy or flat ones the TSFM leads
(0.886 vs.\ GBM 0.902 and Theta 0.917). The thresholds are illustrative; the
inference rests on the mixed model.

\section{Interval Calibration and Sharpness}
\label{app:calib}

The pooled-CRPS parity reported in the main text hides a systematic difference
in how the two model families spend their probability mass. We measure
calibration by the empirical coverage of nominal central intervals (the
fraction of outcomes inside $[q_{10},q_{90}]$ and $[q_{20},q_{80}]$) and by the
average calibration error (ACE), the mean over the nine deciles of
$|\widehat{F}(q_k)-k/100|$, where $\widehat{F}(q_k)$ is the fraction of
outcomes at or below the model's $q_k$. Sharpness is the mean width of the
nominal 80\% interval, $q_{90}-q_{10}$.

The leading foundation models are the best-calibrated forecasters in the
benchmark (Table~\ref{tab:calib}): Chronos-2 and Chronos-Bolt base cover their
nominal 80\% interval to within a point (0.804 and 0.791), and Chronos-2 has
the lowest calibration error (ACE 0.011), with TimesFM-2.5 (0.013) and
Chronos-Bolt base (0.020) next; all beat every specialized baseline. The specialized local models undercover systematically (SES
0.675 and the GBM 0.687 against a nominal 0.80) because their intervals are
sharper (widths 0.60 and 0.64 versus about 0.79 for the Chronos family). That
sharpness is overconfidence: the narrow bands leave 11--13 points more of the
outcome distribution outside the interval than they should. The CRPS parity is
therefore a trade, not a wash: the specialized baselines buy sharpness at the
cost of coverage, while the frozen foundation models are wider but honest.

\begin{table}[h]
  \caption{Interval calibration and sharpness (one-step, 4{,}152 points).
  Coverage is the empirical fraction of outcomes inside the nominal central
  interval (targets 0.80 and 0.60); ACE is the mean absolute gap between
  empirical and nominal frequency across the nine deciles (0 is perfect);
  width is the mean $q_{90}-q_{10}$ (smaller = sharper, not necessarily
  better). Foundation models cover close to nominal with the lowest ACE; the
  specialized baselines are sharper but undercover.}
  \label{tab:calib}
  \centering
  \footnotesize
  \setlength{\tabcolsep}{5pt}
  \begin{tabular}{lrrrr}
    \toprule
    Model & Cov.\ 80\% & Cov.\ 60\% & ACE & Width \\
    \midrule
    Climatology        & 0.633 & 0.460 & 0.068 & 0.750 \\
    Naive              & 0.742 & 0.549 & 0.021 & 0.738 \\
    SES                & 0.675 & 0.492 & 0.046 & 0.601 \\
    GBM                & 0.687 & 0.513 & 0.035 & 0.637 \\
    \midrule
    Moirai-2           & 0.694 & 0.504 & 0.033 & 0.593 \\
    TimesFM-2.5        & 0.760 & 0.567 & 0.013 & 0.671 \\
    Chronos-Bolt small & 0.797 & 0.615 & 0.033 & 0.801 \\
    Chronos-Bolt base  & 0.791 & 0.590 & 0.020 & 0.774 \\
    Chronos-2          & 0.804 & 0.613 & \bfseries 0.011 & 0.799 \\
    \midrule
    Fine-tuned Bolt    & 0.818 & 0.643 & 0.020 & 0.872 \\
    \bottomrule
  \end{tabular}
\end{table}

\section{Robustness Checks}
\label{app:robust}

\paragraph{MASE.} Pooled over test points (2 of 4{,}152 dropped for
near-zero in-sample naive scale): climatology 1.538, DeepAR 1.203, naive
1.052, damped Holt 1.077, GBM 1.028, SES 1.015, Theta 1.010, Chronos-Bolt
small 1.010, Moirai-2 1.003, TimesFM-2.5 1.002, fine-tuned Bolt small 0.990,
Chronos-Bolt base \textbf{0.986}. Averaged within series first: Chronos-Bolt
base \textbf{1.059} (best), Moirai-2 and TimesFM-2.5 1.075, Chronos-2 1.077,
GBM 1.082, Theta 1.082, combination 1.087, SES 1.091, Chronos-Bolt small
1.091. The leading-model ordering is unchanged under either weighting.

\paragraph{Resampling sensitivity (MAE vs.\ GBM, one-sided unless noted).}
Series-block (20k draws): Moirai-2 0.015, TimesFM-2.5 0.018, Chronos-Bolt
base 0.037, Chronos-2 0.146; two-sided: 0.031 / 0.036 / 0.074 / 0.292.
Two-way series$+$year bootstrap: 0.031 / 0.028 / 0.027 / 0.045. Per-year mean
differences favor each of the four TSFMs in 5 of 6 test years. Country
$\times$year clustering gives 0.000--0.002 for the three leaders, but since
paired differences cancel shared shocks, we treat series-level dependence as
primary and do not rest claims on it. Holm across the four large TSFMs
(series level, one-sided): 0.062 / 0.062 / 0.074 / 0.146; none is below
0.05. Vs.\ Theta (series / country$\times$year, 2k draws): base 0.011 /
0.218; Moirai-2 0.001 / 0.101; TimesFM-2.5 0.003 / 0.020. Vs.\ the tuned GBM
(series level): base 0.110, Moirai-2 0.060, TimesFM-2.5 0.063. The
fine-tuned Bolt small is significant against Theta, the GBM, zero-shot Bolt
small, and zero-shot Bolt base (all $p{<}0.001$, series level).

\paragraph{Bad-year sensitivity.} Clipped-probability fractions range from
0.29 (Chronos-Bolt small) to 0.49 (Moirai-2); AUCs are identical under
$[0,1]$ clipping. Raw-event AUCs over the full TSFM field: Chronos-Bolt base
0.742, Chronos-2 0.740, small 0.739, TimesFM-2.5 0.738, SES 0.727, GBM
0.720, naive 0.718, Moirai-2 0.712, climatology 0.508.
Detrended-event AUCs (base rate 0.314): Chronos-Bolt base 0.738, Chronos-2
0.735, small 0.732, TimesFM-2.5 0.728, GBM 0.726, Moirai-2 0.717, SES
0.702. AUC-difference CIs (series-block bootstrap), Chronos-Bolt base:
vs.\ SES raw $[0.001, 0.030]$ ($p{=}0.022$), detrended $[0.024, 0.050]$
($p{<}0.001$); vs.\ GBM raw $[0.007, 0.038]$ ($p{=}0.003$), detrended
$[-0.001, 0.024]$ ($p{=}0.035$).

\paragraph{Moirai-1.1 scale sweep.} relMAE / relCRPS: small (14M) 0.701 /
0.725; base (91M) 0.678 / 0.699; large (311M) 0.690 / 0.708. Non-monotone in
size; every 1.1 checkpoint trails Moirai-2.0-small (0.660 / 0.675) and none
significantly beats Theta or the GBM.

\paragraph{DeepAR configurations.} 15 epochs, hidden size 40: relMAE 0.870.
50 epochs, hidden size 64: 0.795 (reported). Both refit per test year with
explicit lags $\{1,2,3\}$, 100 sample paths.

\paragraph{Operating points (raw bad-year task).} At a fixed alert budget
equal to the base rate (flag 21.8\%), precision equals recall: Chronos-Bolt
base 0.433, Chronos-Bolt small 0.437, GBM 0.436, naive 0.420, SES 0.402.
Recall at 10\% / 20\% false-positive rate: base 0.329 / 0.513, small
0.340 / 0.506, GBM 0.325 / 0.492, naive 0.301 / 0.484, SES 0.278 / 0.447.

\paragraph{Survivorship.} 6{,}591 context-eligible (series, $Y$) pairs lack
an observed outcome (61\% of eligible pairs). 5{,}826 of them (88\%) are
system-wide gaps: no unit of the same country $\times$ crop $\times$ season
reported in $Y$. Ten countries with eligible series publish nothing in
2019--2024 (Angola, Cameroon, Chad, Madagascar, Mauritania, Senegal, South
Sudan, Tanzania, Togo, Zambia). The missing share rises from 45\% of
eligible pairs in 2019 to 87\% in 2024, and is 54\% for maize, 63\% for
sorghum, and 71\% for millet. Excluded and included pairs have the same
prior yield level (mean within-country$\times$crop percentile of the series
mean: 0.505 vs.\ 0.500). The remaining 765 pairs are unit-level gaps in a
system that did report; 206 of those are fresh dropouts (the unit reported
the year before). Before a fresh dropout the last value was below
$-0.5\sigma$ of the series' history in 29.1\% of cases, against 28.8\% for
units that kept reporting. Worst-case bounds for Chronos-Bolt base, scoring
its forecasts on the unobserved pairs as if each were a bad year: all 765
unit-level gaps, AUC 0.742 $\to$ 0.644 and recall at the alert budget 0.433
$\to$ 0.291 (the alarm flags 12.2\% of them); the 206 fresh dropouts only,
AUC 0.712 and recall 0.393 (21.4\% flagged).

\paragraph{QC and imputation-proxy sensitivity.} Excluding 61 QC-flagged
test points and 233 contexts (5.6\%) containing perfectly linear
$\ge$4-year runs: relMAE becomes Theta 0.688, GBM 0.705, Chronos-Bolt base
0.665, fine-tuned Bolt 0.658 ($n{=}3{,}866$). All rankings are intact and
the TSFM--Theta gap is slightly wider.

\paragraph{Interpolation ablation.} Chronos-Bolt base on raw-NaN contexts:
relMAE 0.661 overall (0.577 on the 1{,}425 gap-affected points) vs.\ 0.658
(0.572) with interpolation; difference not significant ($p{=}0.74$), and
the NaN-fed model still beats observed-values Theta ($p{=}0.028$).
Baselines on interpolated grids: Theta 0.676, SES 0.684 (from 0.679 /
0.689); no ranking changes.

\paragraph{Within-season covariates by lead.} relMAE at leads 3/2/1/0
months before harvest. GBM $+$ EO scalars: 0.658 / 0.661 / 0.657 / 0.657
(univariate GBM: 0.693; every lead $p{<}0.001$). Chronos-2 with the same
covariates through its native interface: 0.694 / 0.681 / 0.680 / 0.675
(univariate Chronos-2: 0.664; worse than the EO-equipped GBM at every lead,
$p{\ge}0.999$). Fine-tuned history-only Bolt small (0.653) vs.\ GBM$+$EO at
lead 0 (0.657): statistically indistinguishable ($p{=}0.53$).

\paragraph{TabPFN baseline.} TabPFN-2 on the GBM's lag features (history
only): relMAE 0.664, RMSE 0.400\,t/ha, relCRPS 0.674, bad-year AUC 0.733,
precision and recall 0.441 at the alert budget; per crop (maize / sorghum /
millet) relMAE 0.663 / 0.684 / 0.631 and RMSE 0.451 / 0.338 / 0.356.
Series-block bootstrap on MAE (20k draws, one-sided): better than the GBM
($p{<}0.001$), the tuned GBM ($p{<}0.001$), and Theta ($p{=}0.008$);
indistinguishable from Chronos-Bolt base ($p{=}0.11$ in TabPFN's favor at the
series level, although Chronos-Bolt base has the lower pooled relMAE, 0.658)
and from the fine-tuned Bolt ($p{=}0.40$ in the latter's favor). With the
seven EO scalars of the target season: relMAE 0.632 at lead 3 and 0.632 at
lead 0 (RMSE 0.389 / 0.387; relCRPS 0.645 / 0.643; AUC 0.763 / 0.766;
precision and recall 0.494 / 0.505), better than the EO-equipped GBM
($p{<}0.001$), the fine-tuned Bolt ($p{=}0.004$), and zero-shot Chronos-Bolt
base ($p{<}0.001$). TabPFN was not evaluated at horizons beyond one year.
We used version 2 because its weights are openly licensed; the package
default at the time of writing (version 3.5) is released under a
non-commercial license.

\paragraph{Pre-season covariates: last season's EO.} Before planting, the
only satellite information available is that of earlier seasons. We add the
seven season-aggregate EO scalars of harvest year $Y{-}1$ (available for
93.7\% of test points; missing otherwise) to three covariate-capable models
under the same protocol. relMAE without $\to$ with (series-block bootstrap,
one-sided $p$ for an improvement): GBM 0.693 $\to$ 0.684 ($p{=}0.25$; RMSE
0.403 $\to$ 0.389); TabPFN-2 0.664 $\to$ 0.665 ($p{=}0.67$); Chronos-2 with
the EO history as past covariates 0.664 $\to$ 0.665 ($p{=}0.69$); Chronos-2
with EO lagged one year as a known covariate 0.664 $\to$ 0.690
(significantly worse, $p{<}0.001$). By region (GBM / TabPFN-2 / Chronos-2
past covariates; without $\to$ with): Southern Africa (532 points) 0.877
$\to$ 0.830 / 0.854 $\to$ 0.851 / 0.749 $\to$ 0.747; East Africa (1{,}560)
0.616 $\to$ 0.611 / 0.572 $\to$ 0.576 / 0.609 $\to$ 0.614; West Africa
(1{,}876) 0.693 $\to$ 0.699 / 0.688 $\to$ 0.684 / 0.677 $\to$ 0.676; Sudan
(184) 0.973 $\to$ 0.949 / 0.936 $\to$ 0.938 / 0.940 $\to$ 0.912. Only two of
these twelve comparisons reach nominal significance (TabPFN-2 in West
Africa, $p{=}0.044$; Chronos-2 in Sudan, $p{=}0.004$, on 184 points), and
no region shows a significant gain for more than one model. We also
tested whether last season's EO helps most right after a bad year, when it
could separate a weather shock (rebound expected) from a lasting one: on the
842 test points whose last observed yield was below the 20th percentile of
the earlier history, the GBM gets worse (0.821 $\to$ 0.844) and TabPFN-2
(0.792 $\to$ 0.789) and Chronos-2 (0.812 $\to$ 0.824) do not move. Last
season's satellite record carries little information about the next harvest
beyond what the yield history already contains; the season's own EO does
(previous paragraphs). Climate-mode indices (ENSO, IOD) were not tested.

\section{Reproducibility}
\label{app:repro}

All experiments run on a single laptop CPU (Apple M3 Max, 14 cores, 96\,GB
RAM; macOS~26.5) with no GPU, under Python~3.12, numpy~1.26, pandas~3.0,
PyTorch~2.4.1, LightGBM~4.6, statsforecast~2.0, and gluonts~0.14. Each
zero-shot TSFM pass over the 4{,}152 test points takes minutes, DeepAR
(2{,}000 steps) completes in under an hour. Final configurations: the ten
TSFM checkpoints run at their released defaults (identified by the checkpoint
names in the main tables), each given the observed history truncated to
\texttt{max\_context}${=}32$; the global GBM is a histogram gradient-boosting
quantile regressor over lags, series statistics, trend, and
country/crop/season categoricals; the tuned GBM is selected on 2015--2018
from a 36-configuration grid (learning rate $\in\{0.03, 0.05, 0.1\}$,
iterations $\in\{300, 800\}$, maximum leaf nodes $\in\{15, 31, 63\}$, minimum
samples per leaf $\in\{5, 20\}$; selected: 0.03 / 300 / 31 / 20);
TabPFN-2 (\texttt{tabpfn}~10.3.0, \texttt{ModelVersion.V2}, the openly
licensed weights; defaults, \texttt{ignore\_pretraining\_limits} since the
context exceeds 10{,}000 rows) is given the GBM's features and all rows
before each test year (19{,}717--24{,}038) in context, on an Apple-silicon
GPU (about 15 minutes for the six test years);
the reported DeepAR uses 50 epochs, hidden
size~64, explicit lags $\{1,2,3\}$, and 100 sample paths; and the fine-tuned
model trains Chronos-Bolt small for 2{,}000 steps under
AutoGluon--TimeSeries~1.4. A single global seed governs every stochastic step
(bootstrap resampling, DeepAR sampling, and fine-tuning). The frozen protocol,
all runner scripts
(\texttt{run\_bench.py}, \texttt{eval\_crps.py}, \texttt{run\_scale.py},
\texttt{run\_extra\_models.py}, \texttt{run\_horizon.py},
\texttt{run\_badyear.py}, \texttt{run\_revision\_extras.py},
\texttt{run\_round2\_extras.py}, \texttt{exp\_aaai\_*.py}, \texttt{camera\_ready/*.py}), and per-point
prediction files for every model are available at
\url{https://github.com/azizYaaba/tsfm-yield-africa}.
Implementation notes for reproducers: TimesFM-2.5 emits silent NaN when
compiled with \texttt{max\_context}${>}32$ under \texttt{torch}~2.4
(contexts here are $\le$23 observations, so \texttt{max\_context}${=}32$
loses nothing); Moirai via \texttt{gluonts} requires annual frequency
\texttt{"YE"} with \texttt{pandas}~3; gluonts' lag heuristic rejects
\texttt{"YE"}, so DeepAR needs explicit \texttt{lags\_seq}; and the
fine-tuning run uses AutoGluon--TimeSeries~1.4 in an isolated environment.

\end{document}